%% file: AnonymousSubmission2027.tex
\documentclass[letterpaper]{article} % DO NOT CHANGE THIS
\usepackage{aaai2027}  % DO NOT CHANGE THIS
\usepackage[hyphens]{url}  % DO NOT CHANGE THIS
\usepackage{graphicx} % DO NOT CHANGE THIS
\usepackage{natbib}  % DO NOT CHANGE THIS AND DO NOT ADD ANY OPTIONS TO IT
\usepackage{caption} % DO NOT CHANGE THIS AND DO NOT ADD ANY OPTIONS TO IT
\usepackage{algorithm}
\usepackage{algorithmic}
\usepackage{amsmath} 

\usepackage{newfloat}
\usepackage{listings}
\DeclareCaptionStyle{ruled}{labelfont=normalfont,labelsep=colon,strut=off} % DO NOT CHANGE THIS
\floatstyle{ruled}
\newfloat{listing}{tb}{lst}{}
\floatname{listing}{Listing}

\usepackage{booktabs}

\usepackage{pifont} 
\usepackage[table]{xcolor}
\newcommand{\cmark}{\textcolor{green!60!black}{\ding{51}}} % check
\newcommand{\xmark}{\textcolor{red!75!black}{\ding{55}}}   % x

\usepackage{multirow}

\definecolor{citegray}{RGB}{130,130,130}

\usepackage[bookmarks=false]{hyperref}
\hypersetup{
    colorlinks=true,
    linkcolor=blue,
    citecolor=citegray,
    urlcolor=citegray
}

\title{NIMBUS: Benchmarking Data and Model Design for Long-Horizon Nowcasting}
\author{
    Doyi Kim\textsuperscript{\rm 1}\equalcontrib,
    Yeeun Seong\textsuperscript{\rm 1}\equalcontrib,
    Minseok Seo\textsuperscript{\rm 1},
    Changick Kim\textsuperscript{\rm 1}\corresponding
}
\affiliations{
    \textsuperscript{\rm 1}KAIST\\
    \{doyi.kim, yeeunseong, minseok.seo, changick\}@kaist.ac.kr
}

\begin{document}\nocopyright

\maketitle
\begin{figure*}[!t]
    \centering
    \includegraphics[width=\textwidth]{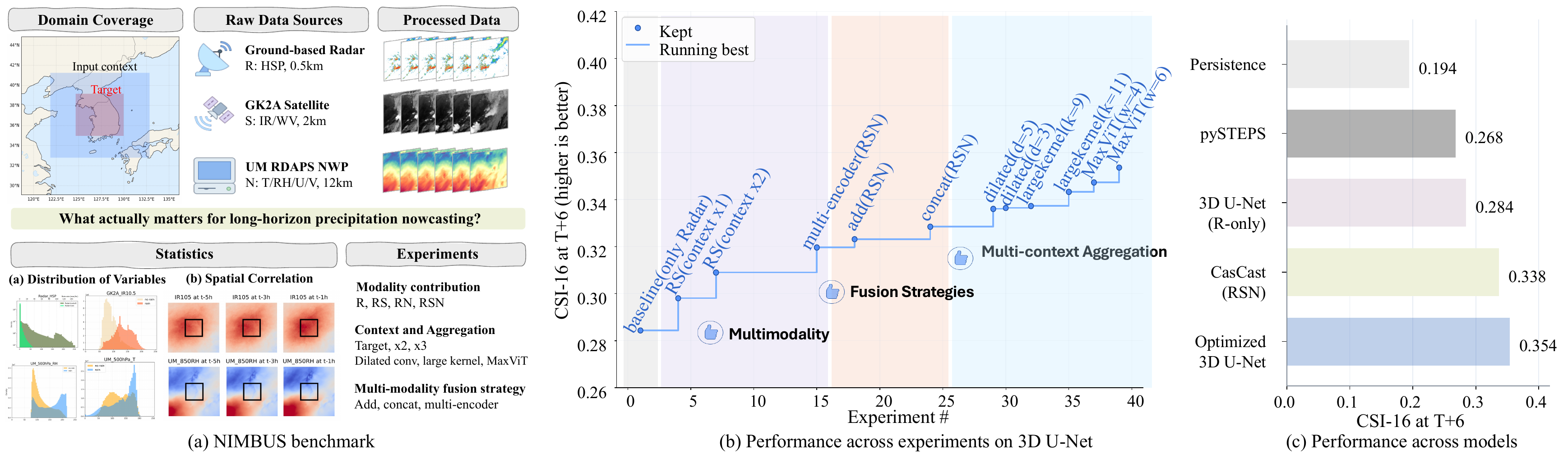}
    \caption{\textbf{Overview of the NIMBUS benchmark and CSI-16 performance}.
    (a) NIMBUS integrates the study domain, multimodal data sources, and processed input sequences, together with statistical analyses used to construct a unified experimental setting.
    (b) Controlled experiments on a 3D U-Net backbone progressively identify effective choices in modality, fusion, spatial context, and context aggregation, showing their joint contribution to performance.
    (c) Comparison of T+6 CSI-16 across representative forecasting models. Incorporating the identified design choices into a standard 3D U-Net improves its long-horizon performance, achieving results comparable to recent forecasting architectures.}
    \label{fig:teaser}
\end{figure*}
\begin{abstract}
Precipitation nowcasting has made substantial progress with data-driven models, yet extending forecast lead times remains underexplored.
Recent studies have incorporated multimodal observations, numerical weather prediction (NWP) outputs, broader spatial context, and sophisticated refinement techniques.
However, because these components are often introduced together with new architectures, it remains unclear whether reported gains arise from architectural advances or from data composition and experimental design.
The lack of public multimodal datasets further limits systematic and reproducible evaluation.
To address these limitations, we introduce NIMBUS, a public multimodal benchmark supporting precipitation forecasts of up to six hours.
Under a unified setting, NIMBUS enables controlled analysis of modality composition, input context, fusion strategies, refinement techniques, and model architectures, allowing their individual contributions to be systematically isolated.
In contrast to prior work, our experiments show that adding more input modalities does not yield monotonic improvements.
Neither broader spatial context nor diffusion-based refinement consistently improves performance across all settings.
By incorporating effective design choices identified through our analysis, a standard 3D U-Net achieves competitive long-horizon forecasting performance, while comparisons with generative models reveal distinct trade-offs between precipitation detection, intensity preservation, and spatial fidelity. 
These findings highlight the importance of evaluating data and model design choices alongside architectural advances, establishing NIMBUS as a reproducible foundation for extended precipitation nowcasting research.
\end{abstract}

\begin{links}
     \link{Code and Datasets}{https://anonymous.4open.science/r/NIMBUS-494}
\end{links}

\section{Introduction}
Precipitation nowcasting, commonly defined as forecasting precipitation up to 6 hours ahead, has long been considered a major challenge because it requires rapidly evolving precipitation systems to be predicted at high spatial resolution~\cite{shi2015convolutional, ravuri2021skilful, gao2022earthformer, gao2023prediff, zhang2023skilful, gong2024cascast, lin2025alphapre, wen2026duocast, wu2026mocast}.
However, most data-driven studies and benchmarks still focus on short-term forecasts with lead times of up to 2--3 hours.
At these horizons, forecasting primarily involves predicting the displacement of existing precipitation systems.
Extending the forecast horizon to 6 hours requires modeling not only their displacement but also precipitation formation, intensification, and dissipation driven by multiscale atmospheric processes, including large-scale circulation and moisture transport~\cite{holton2013introduction}.
Long-horizon precipitation nowcasting therefore extends beyond simple spatiotemporal extrapolation and requires the joint interpretation of atmospheric processes operating across different scales and information from diverse sources.

To address this challenge, recent studies have incorporated multimodal data, including radar, satellite, ground-based observations, and numerical weather prediction (NWP), together with broader spatiotemporal context and increasingly sophisticated fusion and refinement techniques~\cite{sonderby2020metnet,espeholt2022deep,andrychowicz2023deep,gruca2023weather4cast,ma2023mm,sarabia2025rainpro,shi2026wavec2r}.
These components can provide complementary information required for longer-horizon forecasting, and recent methods have reported substantial performance improvements by combining them.

The central problem, however, is not whether performance has improved, but whether the sources of these improvements can be identified and independently verified.
Existing studies often change input modalities, spatial context, fusion strategies, refinement procedures, and model architectures simultaneously.
Consequently, it is difficult to determine whether reported gains arise from the representational capacity of new architectures, from additional data and broader context, or from specific experimental choices.
Moreover, some methods rely on datasets that are not fully public, different preprocessing procedures, or inconsistent evaluation protocols, while the complete code and training configurations required for reproduction are not always available~\cite{sonderby2020metnet,espeholt2022deep,andrychowicz2023deep}.
These limitations hinder independent reproduction and comparison under consistent conditions, making it difficult to determine which components provide genuinely generalizable improvements.

This issue extends beyond reproducibility to equity in data access.
The relevant criterion is not simply whether the raw data are free, but whether the exact inputs and preprocessing procedures used in a study are disclosed so that researchers can reproduce experiments under the same conditions.
High-resolution operational products such as HRRR~\cite{dowell2022high} may be publicly available but are geographically limited, and data of comparable quality and resolution are not available in every region~\cite{andrychowicz2023deep}.
Collecting such operational products over long periods and aligning them with heterogeneous observations also requires substantial storage, computational resources, and domain expertise.
Public access to raw data alone therefore does not fully remove barriers to participation.
The aligned inputs and reproducible processing procedures used in actual experiments must also be made available.
Because the societal impacts of extreme precipitation are not confined to particular countries, establishing a public evaluation environment that can be used regardless of regional or institutional data-processing capacity is an important social objective.

As shown in Fig.~\ref{fig:teaser}-(b), performance improvements may arise from the cumulative effects of choices in data composition, input context, fusion, and refinement rather than from a single dominant architectural innovation.
Advancing long-horizon precipitation nowcasting therefore requires moving beyond increasingly complex models toward controlled analysis of \textit{which information and design choices actually improve performance and how their effects vary across forecast lead times}.

This raises a fundamental question: \textit{What actually matters for long-horizon precipitation nowcasting?}
To address this question, we introduce \textbf{NIMBUS}, a public multimodal benchmark supporting precipitation forecasts of up to 6 hours (Fig.~\ref{fig:teaser}-(a)).
NIMBUS integrates radar, satellite, and operational analysis fields from the UM-based regional prediction system.
Accordingly, the accessibility of NIMBUS is determined not solely by the geographic origin of a particular NWP system, but by whether the exact inputs and complete reproduction pipeline required for the experiments are made equally available to all researchers.

Under unified data and evaluation protocols, NIMBUS systematically examines three key dimensions.
\textbf{(S1) Multimodality} investigates how heterogeneous information sources contribute to forecasting performance and which modalities should be selected for different target lead times.
\textbf{(S2) Multi-context aggregation} examines how the extent and scale of input context should be configured and aggregated according to the spatiotemporal characteristics of each modality.
\textbf{(S3) Model design} evaluates, under controlled conditions, how multimodal representation and fusion, forecast refinement, and architectural choices affect performance.
This framework departs from existing evaluation practices in which data and models are modified simultaneously, allowing the individual contribution of each design choice to be isolated and verified.

Our controlled experiments show that the optimal modality composition varies by lead time: real-time observations benefit short-term forecasts, whereas UM-based NWP becomes more effective at longer horizons.
Neither broader spatial context nor diffusion-based refinement provides universal gains. Applying these design choices to a standard 3D U-Net yields competitive long-horizon forecasting performance
(Fig.~\ref{fig:teaser}-(c)).
NIMBUS provides public data and unified protocols for rigorous, reproducible evaluation while reducing infrastructure-related barriers to research participation.

%%%%%%%%%%
\begin{table*}[t]
\centering
\caption{Comparison of \textbf{existing precipitation forecasting datasets and representative model-based systems} with the proposed benchmark. “Multi Context” indicates whether each modality is provided with its own spatial context. “Curated” indicates whether the dataset supports standardized and reproducible evaluation with fixed data sequences and consistent evaluation protocols. (R: radar, S: satellite, N: NWP data, G: gauge).}

\label{tab:dataset_comparison}
\resizebox{\textwidth}{!}{
\begin{tabular}{l|llcccc|c}
\toprule
\textbf{Dataset} & \textbf{Input Modality} & \textbf{Input Resolution} & \textbf{Lead Time} & \textbf{MultiModal} & \textbf{Multi Context} & \textbf{Curated}  & \textbf{Public} \\ 
\midrule
\rowcolor{gray!15}
\multicolumn{8}{l}{\textbf{Benchmark / Dataset}} \\
HKO-7~\cite{shi2017deep} & R & 2 km & - & \xmark & \xmark  & \xmark & \cmark \\
Shanghai~\cite{chen2020deep}& R & 1 km & - & \xmark & \xmark & \xmark & \cmark \\
CIKM & R & 1 km & 1 h & \xmark & \xmark & \cmark & \cmark \\
SEVIR~\cite{veillette2020sevir} & R + S & 1 km(R), 0.5-2 km(S) & 1 h & \cmark &\xmark & \cmark & \cmark \\
MeteoNet~\cite{larvor2021meteonet} & R + S + N + G & $0.01^{\circ}$(R), $0.03^{\circ}$(S), $0.1^{\circ}$(N) & - & \cmark  &\xmark & \xmark & \cmark \\ %ma2023mm
RainF~\cite{choi2021rain} & R + S + G & 0.5 km(R), $0.1^{\circ}$(S), 13 km(G) & - & \cmark &\xmark & \xmark &\cmark \\
\rowcolor{gray!15}
\multicolumn{8}{l}{\textbf{Model / Method}} \\
%Weather4Cast~\cite{gruca2023weather4cast} & R + S & 2 km(R), 3 km(S) & 8 h & \cmark &\cmark & \cmark & \tmark \\
MetNet~\cite{sonderby2020metnet} & R + S & 1 km(R, S) & 8 h & \cmark &\cmark & - &\xmark  \\
MetNet-2~\cite{espeholt2022deep} & R + S + N & 1 km(R, S), 3 km(N) & 12 h & \cmark &\cmark & - & \xmark  \\
MetNet-3~\cite{andrychowicz2023deep} & R + S + N + G & 4 km(R, N, G), 8 km(R, S) & 24 h & \cmark &\cmark & - & \xmark  \\
RainPro-8~\cite{sarabia2025rainpro} & R + S + N & 4 km(R), 8 km(R, S), 16 km(N) & 8 h & \cmark &\cmark & - & \xmark \\
\midrule
\textbf{Ours} & R + S + N & 2 km(R, S), 12 km(N) & 6 h  & \cmark &\cmark & \cmark & \cmark \\
\bottomrule
\end{tabular}
}
%\vspace{2pt}
\raggedright
{\footnotesize  * \cmark: supported \quad \xmark: not supported}
\end{table*}

%%%%%%%%%%
\section{Related Work}
\subsection{Open Academic Benchmarks for Nowcasting}
Data-driven precipitation forecasting~\cite{shi2015convolutional, gao2022earthformer, gao2023prediff, yu2024diffcast, gong2024cascast, yoon2024probabilistic, lin2025alphapre, hoonextreme, wen2026duocast, wu2026mocast, feng2025perceptually, xu2026syncast, schusterbauer2026probabilistic} has emerged as an alternative to traditional numerical weather prediction (NWP) and radar echo extrapolation~\cite{germann2002scale}.
This progress has been supported by open benchmarks, summarized in Tab.~\ref{tab:dataset_comparison}. While some of these, such as HKO-7~\cite{shi2017deep} and MeteoNet~\cite{larvor2021meteonet}, provide raw observational streams without standardized evaluation protocols (indicated as `-' in Lead Time), others like SEVIR~\cite{veillette2020sevir} and CIKM offer curated and reproducible settings but remain limited to short forecast horizons.

Early convolution and recurrent models, such as ConvLSTM~\cite{shi2015convolutional}, PredRNN~\cite{wang2017predrnn} and TrajGRU~\cite{zeng2022prediction}, are prone to error accumulation over time and are therefore naturally optimized for short-range prediction.
More recent architectures, including Earthformer~\cite{gao2022earthformer}, PreDiff~\cite{gao2023prediff}, DiffCast~\cite{yu2024diffcast}, and CasCast~\cite{gong2024cascast}, improve spatiotemporal modeling, prediction quality, and ensemble forecasting, but their scope remains largely confined to very short-range nowcasting.

The limitation is partly associated with radar-dominated benchmark configurations. Radar provides direct information on current precipitation but limited environmental context for predicting subsequent formation, intensification, and decay at longer horizons.
Recent studies~\cite{yu2025integrating, kuccuk2024transformer, shi2026wavec2r} have therefore explored multimodal integration for extended forecasting, but they rely on ad hoc combinations of existing datasets without standardized protocols. Consequently, current benchmarks remain less suited for systematically analyzing how modality composition and spatial context affect long-lead nowcasting.

\subsection{Closed Industrial Systems and Unclear Designs}
In contrast, industrial-scale systems like the MetNet series~\cite{sonderby2020metnet, espeholt2022deep, andrychowicz2023deep} and RainPro-8~\cite{sarabia2025rainpro} have demonstrated the potential of combining data sources such as radar, weather station, satellite, and NWP with large-scale spatial context.
These systems suggest that multiscale modeling is essential for extending forecast horizons. However, the success of these systems introduces a degree of ambiguity. 
Because their combined factors such as datasets, preprocessing pipelines, implementation details, and evaluation protocols are often not fully public, it is difficult to decompose which factors are responsible for the reported gains.

This challenge is further compounded by the entanglement of design factors. For instance, increasing input context is typically coupled with concurrent changes in model capacity or fusion strategies. Various mechanisms, including the local-global attention in Earthformer~\cite{gao2022earthformer} and the axial attention, dilated convolutions, or MaxViT~\cite{tu2022maxvit} used in the MetNet series~\cite{sonderby2020metnet, espeholt2022deep, andrychowicz2023deep}, have been proposed to capture long-range dependencies. However, their individual contributions are rarely disentangled from other data-side factors. As a result, follow-up research often attempts to reproduce the high performance of these complex designs without a clear understanding of the underlying principles that drive success.

There is a clear gap between reproducible but short-range academic benchmarks and high-performance but opaque industrial systems. We provide a unified framework to isolate and evaluate the impact of multimodality, spatial context, and fusion strategies.

\section{NIMBUS}
NIMBUS is a public, curated benchmark designed to support systematic analysis of precipitation nowcasting over lead times of up to 6 hours. It provides three complementary data modalities -- radar, satellite, and numerical weather prediction (NWP) data -- with modality-specific spatial contexts. The benchmark consists of curated precipitation events covering different stages of the precipitation life cycle, including formation, maturation, and dissipation. 

\begin{figure*}[!t]
    \centering
    \includegraphics[width=0.93\textwidth]{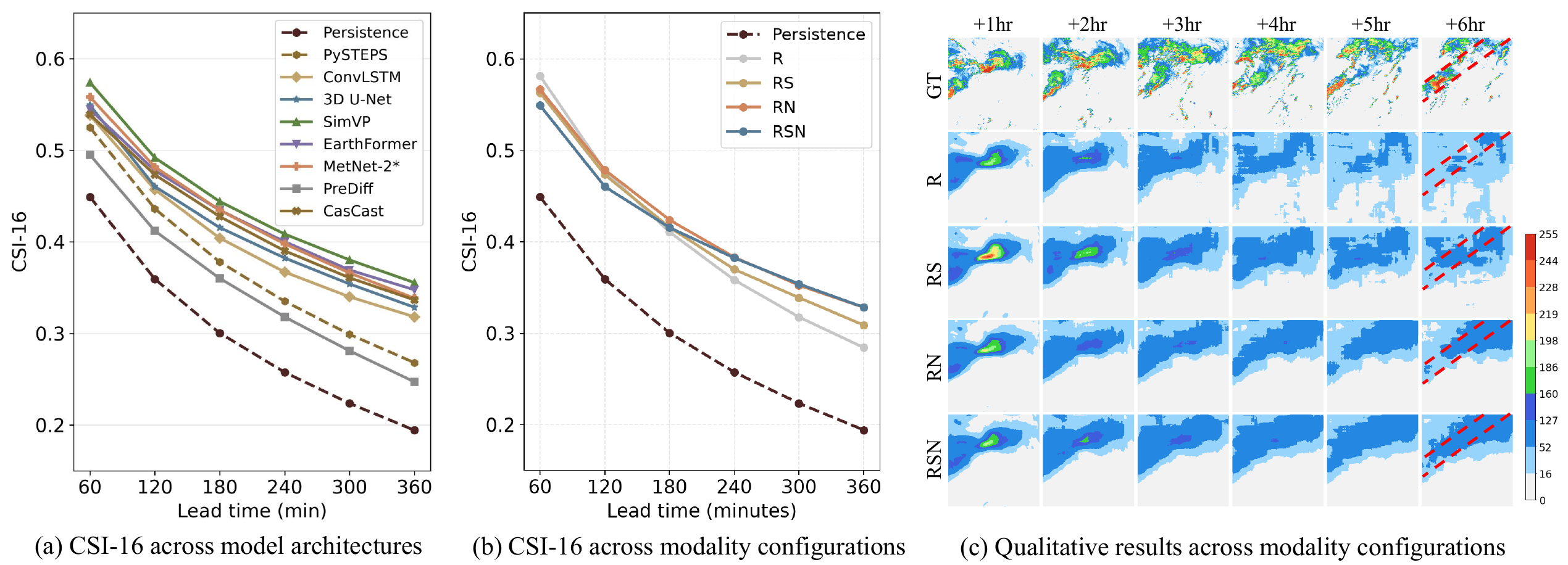}
    \caption{(a) Comparison of \textbf{different forecasting architectures} across lead times under the RSN setting. (b) Quantitative evaluation of 3D U-Net across lead times for \textbf{different modality configurations}: radar only (R), radar + satellite (RS), radar + NWP (RN), and radar + satellite + NWP (RSN). All CSI-16 values are reported under the P1 pooling setting. (c) \textbf{Qualitative visualization} of predicted precipitation fields over time. Red dashed lines are overlaid to visually assess spatial alignment of predicted
precipitation structures.}
    \label{fig:fig_modality} 
\end{figure*}

\subsection{Data Sources\protect\footnote{All data were collected from the Korea Meteorological Administration (\url{https://apihub.kma.go.kr})}}

\textbf{Radar.}
We use radar-based precipitation data measured in mm/hr. 
To preserve extreme events, we apply a piecewise normalization, where different intensity ranges are normalized separately and mapped to [0, 1]. The
design of the encoding function is guided by the decoder formulation used in SEVIR~\shortcite{veillette2020sevir}.
The target region is centered at ($37.06^\circ$N, $127.28^\circ$E), covering an area of 896 $\times$ 896 pixels at 0.5 km resolution. 
%This region is selected to exclude masked areas and ensure valid coverage.

\textbf{Satellite.}
We use geostationary satellite observations from GK2A, including IR10.5 $\mu$m and WV6.09 $\mu$m channels. The IR channel relates to cloud-top properties, while the WV channel captures mid- to upper-level moisture.
Both are converted to brightness temperature and normalized. Satellite inputs are extracted over a larger spatial context centered at the same location as the radar, covering a region with twice the spatial extent at 2 km resolution.

\textbf{Numerical Weather Prediction.}
We use analysis fields from the Regional Data Assimilation and Prediction System (RDAPS), a UM(Unified Model)-based regional forecasting model with a spatial resolution of 12 km. Since not all variables and pressure levels contribute equally to precipitation forecasting~\cite{espeholt2022deep, sarabia2025rainpro}, we avoid using the full atmospheric variable set. We instead select precipitation-relevant variables (e.g., temperature, relative humidity, and wind fields at 500 and 850 hPa levels), following common practice. Each NWP variable is normalized using z-score normalization based on the training-set statistics. The NWP domain is cropped to match the satellite cropped area.

\subsection{Data Compilation}
All inputs are resized to 224 $\times$ 224 and concatenated along channels. The extended context is designed to capture upstream and distant atmospheric conditions. Assuming typical storm motion speeds of 10--15 m/s, air masses can travel 200--300 km within 6 hours, motivating the use of a $\times$2 larger input region~\cite{holton2013introduction} in our main experiment.

Radar inputs consist of 6 frames at 10-minute intervals, while satellite and NWP inputs are hourly, following recent large-context forecasting designs~\cite{espeholt2022deep,andrychowicz2023deep}. 
NWP data are linearly interpolated from 6-hour intervals to match this resolution. The target is defined as 6 future radar frames at 1-hour intervals.

The dataset spans from 2021 to 2024 for training and validation, and 2025 for testing. 
Rain events were identified based on the rain-area fraction and rain rate conditions. 
In total, the dataset contains 7,284 training/validation samples and 2,105 test samples. 
NIMBUS is stored as NumPy files requiring 83 GB of disk space. It also provides curated precipitation event lists with input and target timestamps to support standardized benchmarking.
Further analyses of the dataset characteristics are provided in Supplementary Material.

\begin{table*}[t]
\centering
\caption{Comparison of \textbf{forecasting performance across model architectures}. All learning-based models use RSN inputs with channel-wise concatenation. CSI-16 is reported at T+1, T+3, and T+6, while CSI-th and the remaining metrics are averaged over the six hourly lead times. For deterministic forecasts, CRPS reduces to MAE.}
\label{tab:model_comparison}

\resizebox{\textwidth}{!}{
\begin{tabular}{l|ccc|ccc|cccccccc}
\toprule
\multirow{2}{*}{\textbf{Method}} &
\multicolumn{3}{c|}{\textbf{CSI-16}~$\uparrow$} &
\multicolumn{3}{c|}{\textbf{CSI-th}~$\uparrow$} &
\multirow{2}{*}{\textbf{RMSE}~$\downarrow$} &
\multirow{2}{*}{\textbf{FSS}~$\uparrow$} &
\multirow{2}{*}{\textbf{HSS}~$\uparrow$} &
\multirow{2}{*}{\textbf{POD}~$\uparrow$} &
\multirow{2}{*}{\textbf{FAR}~$\downarrow$} &
\multirow{2}{*}{\textbf{FBI}~$\to 1$} &
\multirow{2}{*}{\textbf{CRPS/MAE}~$\downarrow$} &
\multirow{2}{*}{\textbf{RAPSD-LSD (dB)}~$\downarrow$} \\
\cmidrule(lr){2-4} \cmidrule(lr){5-7}
& T+1 & T+3 & T+6 & 16 & 160 & 219 & & & & & & & & \\
\midrule
Persistence & 0.449 & 0.300 & 0.194 & 0.297 & 0.103 & 0.032 & 0.142 & 0.410 & 0.182 & 0.226 & 0.790 & \underline{1.103} & 0.065 & \textbf{3.377} \\
Pysteps~\cite{pulkkinen2019pysteps} & 0.525 & 0.378 & 0.268 & 0.374 & \underline{0.142} & \textbf{0.036} & 0.124 & 0.460 & \underline{0.246} & \underline{0.272} & 0.720 & \textbf{0.989} & 0.054 & \underline{3.673} \\
\midrule
ConvLSTM~\cite{shi2015convolutional} & 0.538 & 0.404 & 0.318 & 0.404 & 0.017 & 0.000 & 0.096 & 0.443 & 0.147 & 0.179 & \textbf{0.274} & 0.371 & 0.053 & 14.918 \\
3D U-Net~\cite{cciccek20163d} & 0.549 & 0.416 & 0.328 & 0.415 & 0.019 & 0.000 & \underline{0.095} & \textbf{0.468} & 0.155 & 0.191 & 0.310 & 0.388 & 0.054 & 15.417 \\
SimVP~\cite{gao2022simvp} & \underline{0.574} & \textbf{0.444} & \textbf{0.355} & \textbf{0.442} & 0.017 & 0.000 & \textbf{0.091} & 0.443 & 0.167 & 0.179 & \underline{0.278} & 0.322 & 0.048 & 18.927 \\
Earthformer~\cite{gao2022earthformer} & 0.545 & \underline{0.434} & \underline{0.348} & \underline{0.429} & 0.011 & 0.000 & 0.095 & 0.452 & 0.163 & 0.186 & 0.486 & 0.367 & 0.050 & 18.004 \\
MetNet-2*~\cite{espeholt2022deep} & 0.558 & \underline{0.434} & 0.338 & \underline{0.429} & 0.019 & 0.000 & 0.093 & 0.450 & 0.160 & 0.175 & 0.302 & 0.329 & 0.050 & 16.465 \\
\midrule
PreDiff~\cite{gao2023prediff} & 0.506 & 0.362 & 0.250 & 0.356 & 0.023 & 0.000 & 0.101 & 0.411 & 0.141 & 0.148 & 0.649 & 0.321 & \textbf{0.036} & 11.032 \\
%PreDiff~\cite{gao2023prediff} & 0.495 & 0.360 & 0.247 & 0.352 & 0.046 & 0.003 & \textbf{0.101} & 0.462 & 0.161 & 0.186 & 0.722 & 0.459 &  &  \\
CasCast~\cite{gong2024cascast} & 0.539 & 0.427 & 0.338 & 0.421 & \textbf{0.179} & \underline{0.031} & 0.115 & \underline{0.466} & \textbf{0.291} & \textbf{0.391} & 0.717 & 1.647 & 0.042 & 10.884 \\
RainPro-8~\cite{sarabia2025rainpro} & \textbf{0.582} & 0.391 & 0.218 & 0.377 & 0.031 & 0.000 & 0.103 & 0.299 & 0.129 & 0.107 & 0.222 & 0.146 & \underline{0.041} & 29.550 \\
\bottomrule
\end{tabular}
}
\end{table*}

\section{Experimental Setup}
\paragraph{Baseline Selection.}
Given a sequence of six past frames per modality, the task is to predict the subsequent six frames over the full 6-hour nowcasting horizon.
We select baselines that represent major forecasting paradigms: Persistence and pySTEPS as traditional non-learning approaches; ConvLSTM~\cite{shi2015convolutional} as an autoregressive recurrent model; 3D U-Net~\cite{cciccek20163d}, SimVP~\cite{gao2022simvp}, and Earthformer~\cite{gao2022earthformer} as direct sequence-to-sequence models; MetNet-2~\cite{espeholt2022deep} as a lead-time-conditioned model; PreDiff~\cite{gao2023prediff} and CasCast~\cite{gong2024cascast} as diffusion-based forecasting models; and RainPro-8~\cite{sarabia2025rainpro} as a probabilistic precipitation  forecasting model.
Together, these baselines enable comparisons across classical extrapolation, autoregressive prediction, direct multi-frame prediction, lead-time conditioning, and generative refinement.

We use 3D U-Net as the backbone for our controlled ablation studies because it is a simple, widely applicable architecture that can accommodate heterogeneous spatiotemporal inputs without imposing a specialized forecasting mechanism.
Its general design allows changes in modality composition, input context, fusion, and refinement to be evaluated independently, reducing the likelihood that the observed effects arise from model-specific components.
Detailed information is provided in the Supplementary Material. 

\textbf{Evaluation.} 
We evaluate performance using the Critical Success Index (CSI) at thresholds ${\{16, 74, 133, 160, 181, 219}\}$. We additionally report RMSE, Fractions Skill Score (FSS), Heidke Skill Score (HSS), Probability of Detection (POD), False Alarm Ratio (FAR), and Frequency Bias Index (FBI). RMSE measures pixel-wise intensity error, while FSS evaluates spatial agreement over local neighborhoods. HSS accounts for agreement expected by chance, whereas POD measures the fraction of observed events that are correctly detected. FAR measures false alarms among predicted events, and FBI quantifies systematic overprediction or underprediction of precipitation frequency. 

We also evaluate probabilistic forecasting skill using the Continuous Ranked Probability Score (CRPS), which reduces to the mean absolute error (MAE) for deterministic forecasts. Radially averaged power spectral density log-spectral distance (RAPSD-LSD) is used to assess discrepancies in the spatial frequency characteristics of predicted and observed precipitation fields. These metrics complement categorical and pixel-wise measures by evaluating probabilistic skill and spatial spectral fidelity.

\textbf{Implementation Details.} All experiments are conducted on a single NVIDIA H200 GPU (140 GB memory). Models are trained for 100 epochs using the AdamW optimizer with an initial learning rate of $1\times10^{-3}$ and a batch size of 12. We apply cosine annealing with $T_{\max}=100$ and $\eta_{\min}=1\times10^{-6}$. The checkpoint achieving the lowest validation loss is selected for evaluation.

We define four input configurations according to their modality combinations: radar only (R), radar and satellite (RS), radar and NWP (RN), and radar, satellite, and NWP (RSN).
The optimized 3D U-Net combines target-sized radar inputs with ×2 satellite and NWP contexts, channel-wise concatenation, and MaxViT-based context aggregation with an attention window size of six.
Following prior work~\cite{sonderby2020metnet}, all baselines fuse multiple input modalities through channel-wise concatenation.

\section{Results}

\begin{figure*}
    \centering
    \includegraphics[width=1\textwidth]{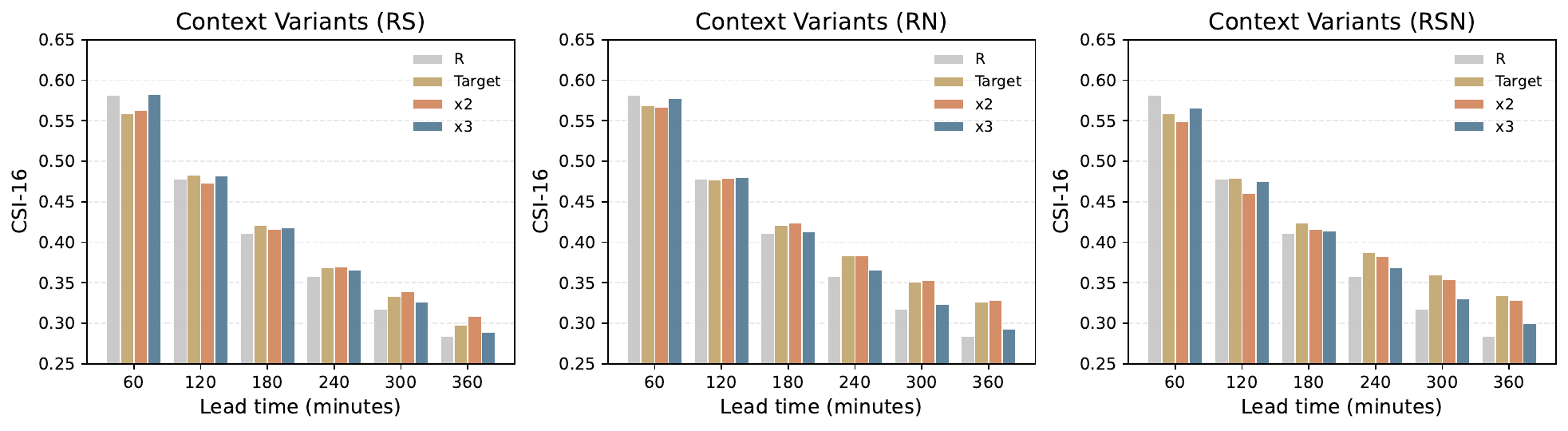}
    \caption{\textbf{Impact of input context size} across different modality settings (RS, RN, RSN) at CSI-16. Target denotes using inputs with the same spatial extent as the prediction region, while ×2 and ×3 indicate enlarged input contexts covering ×2 and ×3 larger spatial areas, respectively.}
    \label{fig:fig_context_ab}
\end{figure*}

\subsection{Baseline Performance on the NIMBUS Dataset}
\paragraph{CSI-16 Performance Across Lead Times}
Figure~\ref{fig:fig_modality}-(a) compares the forecasting performance of the baseline models on NIMBUS across lead times.
We focus on CSI-16 to assess broad precipitation occurrence, 
while higher-threshold results are reported separately 
in Tab.~\ref{tab:model_comparison}.

Forecasting skill consistently decreases with increasing 
lead time across all baselines.
Diffusion-based predictions, despite their sharper 
precipitation structures, are more sensitive to spatial 
displacement errors, which can penalize even visually 
plausible predictions.
In contrast, direct sequence-to-sequence models such as 
SimVP and Earthformer maintain relatively high CSI-16 
throughout the forecasting horizon.
Their regression objectives tend to produce smoother 
predictions, suppressing localized precipitation intensity 
but increasing spatial overlap with observed precipitation 
regions at a low threshold.
These results highlight the challenge of preserving 
both structural sharpness and spatiotemporal consistency 
in long-horizon nowcasting.

\paragraph{CSI-16 Performance Across Input Modalities}
Figure~\ref{fig:fig_modality}-(b) compares the CSI-16 performance of 3D U-Net under four input configurations: radar only (R), radar and satellite (RS), radar and NWP (RN), and radar, satellite, and NWP (RSN).
At short lead times, the radar-only configuration achieves the highest performance, indicating that recent radar observations provide sufficient information for predicting near-future precipitation.
However, as the lead time increases, the performance of the radar-only configuration degrades more rapidly, whereas RSN achieves the highest performance at longer lead times.
This shift demonstrates that satellite and NWP information becomes increasingly important as the forecasting task moves beyond short-term extrapolation toward predicting precipitation formation, intensification, and dissipation.
Since most existing precipitation nowcasting models are primarily developed using radar-only inputs, long-horizon multimodal forecasting requires fusion strategies that can effectively exploit these complementary information sources.

Figure~\ref{fig:fig_modality}-(c) presents qualitative results across input modalities and lead times.
As the number of input modalities increases, the prediction of the overall precipitation trend and spatial distribution improves.
Nevertheless, none of the input configurations accurately reproduces fine-scale precipitation structures at the 6-hour lead time.
This result indicates that preserving fine-scale precipitation patterns remains an important challenge for 6-hour precipitation forecasting.

\paragraph{Performance Across Forecasting Paradigms}

Table~\ref{tab:model_comparison} compares representative forecasting models on the NIMBUS dataset.
Among the learning-based models, SimVP achieves the highest CSI-16 at T+3 and T+6 and the lowest RMSE, while RainPro-8 performs best at T+1, demonstrating strong performance in predicting broad precipitation occurrence.
However, deterministic regression models achieve near-zero CSI at stronger precipitation thresholds, reflecting their tendency to smooth intense precipitation structures.
In contrast, CasCast better preserves heavy precipitation, achieving the highest CSI-160, HSS, and POD, although its high FAR and FBI indicate substantial false alarms and overprediction.
The lower CRPS and RAPSD-LSD of diffusion-based models compared with deterministic models further highlight their advantages in probabilistic forecasting and spectral fidelity, despite their relatively low CSI-16.
Meanwhile, pySTEPS remains competitive at strong precipitation thresholds because it advects existing radar echoes while preserving their intensity.
However, this result should not be interpreted as evidence that extrapolation alone is sufficient for long-horizon forecasting.
At longer lead times, pySTEPS achieves lower CSI-16 than most learning-based models and cannot exploit the satellite and NWP information associated with precipitation formation, development, and dissipation.

Existing precipitation forecasting models have predominantly been developed and evaluated under radar-only settings with lead times shorter than two hours.
Their limited performance under the RSN setting may therefore reflect an inability to effectively exploit heterogeneous inputs, rather than a lack of useful information in the additional modalities.
These findings highlight that long-horizon forecasting with RSN inputs remains underexplored and that simply concatenating input modalities is insufficient.

\begin{figure*}[t]
    \centering
    \includegraphics[width=0.9\textwidth]{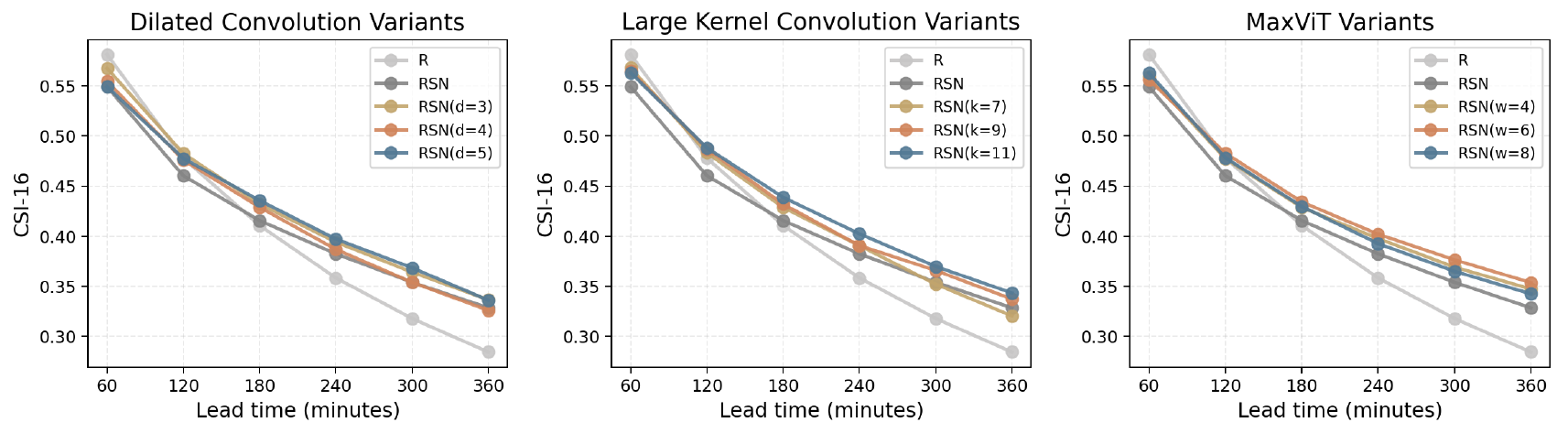}
    \caption{CSI-16 comparison of \textbf{different multi-context aggregation methods} across lead times. We evaluate dilated convolutions, large-kernel convolutions, and MaxViT-based designs,  where $d$, $k$, and $w$ denote the dilation rate, spatial kernel size, and attention window size, respectively. Increasing receptive field through these variants consistently improves performance over the baseline.}
    \label{fig:fig_variant_ab} 
\end{figure*}

\subsection{Evaluation of Architectural Design Choices}
\paragraph{Input Context Size.} 
Previous studies have treated broad spatial context as an important component of precipitation forecasting, based on the intuition that a larger input region provides upstream atmospheric information relevant to future precipitation evolution~\cite{sonderby2020metnet,espeholt2022deep,andrychowicz2023deep,gruca2023weather4cast,ma2023mm,sarabia2025rainpro,shi2026wavec2r}.
Motivated by this assumption, we systematically analyze the effect of input context size on forecasting performance under the R, RS, RN, and RSN settings.
Target denotes inputs covering the same spatial extent as the prediction region, while $\times2$ and $\times3$ denote inputs covering spatial regions two and three times larger than the target region, respectively.
Since radar coverage remains fixed and satellite and NWP inputs are resized to $224 \times 224$, these experiments reflect a trade-off between spatial coverage and resolution.

As shown in Fig.~\ref{fig:fig_context_ab}, context size substantially affects forecasting performance, yet no single configuration consistently performs best across all settings.
The optimal context varies with both the modality combination and forecast lead time.
In some settings, enlarging the context improves performance, whereas in others, it provides little benefit or even degrades performance.
These results indicate that context size should be selected according to the target region, available input modalities, and forecast lead time, rather than treated as a fixed architectural choice.

\paragraph{Multi-Context Aggregation Module.}
The preceding experiments demonstrate that the effectiveness of broad spatial context varies with the modality combination and forecast lead time.
However, in addition to the input extent, how spatial information is aggregated within the model is also important.
To investigate this, we apply three strategies commonly used in precipitation forecasting to the same 3D U-Net backbone: dilated convolution, MaxViT-based multi-axis attention~\cite{tu2022maxvit}, and large-kernel convolution~\cite{lau2024large}.

As shown in Fig.~\ref{fig:fig_variant_ab}, dilated and large-kernel convolutions generally achieve higher performance as the dilation rate and kernel size increase, demonstrating the importance of a broad receptive field.
In contrast, MaxViT, which combines local window attention with global grid attention, achieves the highest performance across most lead times, with $w=6$ providing the most stable results.
This finding suggests that global attention is particularly effective for precipitation forecasting because precipitation movement and development are influenced not only by local patterns but also by upstream atmospheric states and broader environmental conditions.

\begin{figure}[t!]
    \centering
    \includegraphics[width=0.9\columnwidth]{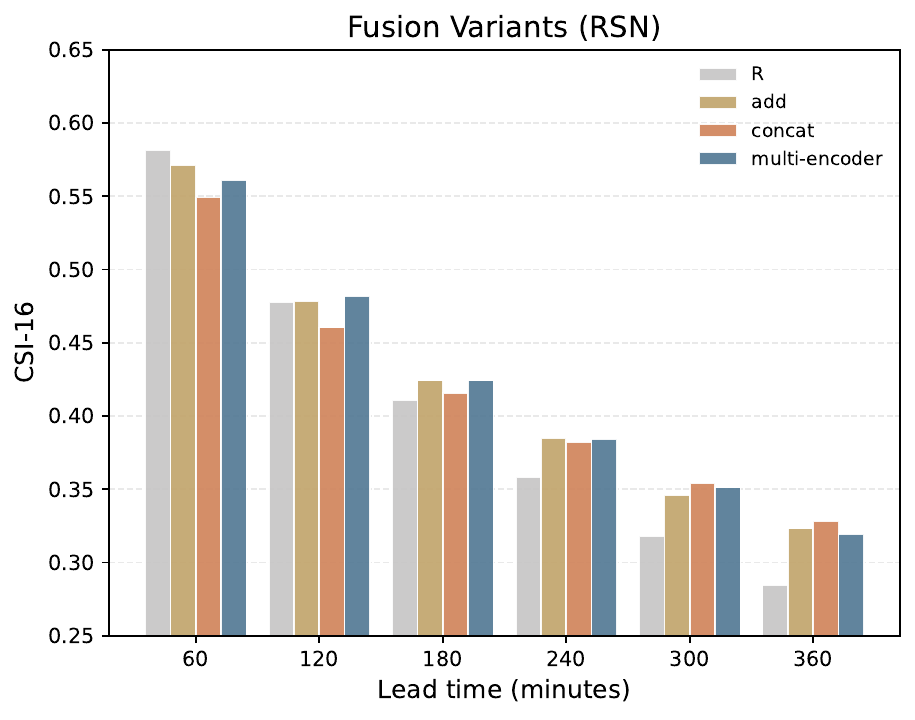}
    \caption{CSI-16 comparison across \textbf{data fusion strategies} on RSN setting. We evaluate element-wise addition (add), channel concatenation (concat), and multi-encoder fusion. }
    \label{fig:fig_fusion} 
\end{figure}

\paragraph{Multimodal Fusion Strategies.}
Figure~\ref{fig:fig_fusion} analyzes different strategies for integrating heterogeneous input modalities.
We compare element-wise feature addition, channel-wise concatenation, and a multi-encoder architecture that independently extracts modality-specific features before concatenating them.
The results show that simple channel-wise concatenation achieves the highest overall performance, consistent with previous findings that straightforward feature concatenation can serve as a strong multimodal baseline~\cite{sonderby2020metnet}.
However, this result does not imply that concatenation is intrinsically optimal for multimodal precipitation forecasting.
Instead, it indicates that concatenation is the most effective among the commonly used fusion strategies considered here, while more sophisticated methods that explicitly model the distinct spatial, temporal, and physical characteristics of each modality may provide further improvements. 

\section{Social Impact}
NIMBUS was motivated by practical challenges in operational precipitation forecasting. While existing academic benchmarks predominantly focus on radar-only forecasting, operational forecasting systems often require the integration of heterogeneous observations and NWP data. However, practitioners have limited systematic evidence on how to configure these data sources, spatial contexts, and fusion strategies.

By releasing aligned multimodal data and a common evaluation protocol, NIMBUS reduces repeated data preparation efforts and enables practical design questions to be investigated through reproducible experiments. Its primary contribution is therefore to provide shared research infrastructure that lowers barriers to multimodal precipitation forecasting research, rather than to demonstrate direct improvements in operational warning systems.

\section{Conclusion}
We introduced NIMBUS, a public multimodal benchmark for systematic evaluation of precipitation nowcasting up to six hours. Our experiments demonstrate that the benefits of additional modalities, spatial context, fusion strategies, and stochastic refinement depend on the forecast horizon and evaluation objective. Incorporating effective design choices into a standard 3D U-Net yields competitive long-horizon forecasting performance, while comparisons across forecasting paradigms reveal distinct trade-offs in precipitation detection, intensity preservation, and spatial fidelity. NIMBUS provides a shared and reproducible foundation for investigating these trade-offs and advancing multimodal precipitation forecasting research.

\bibliography{aaai2027}

\clearpage
\appendix

\input{Supple}

\end{document}

%% file: Supple.tex
\section{Supplementary Material}

\subsection{Supplementary Overview} This supplementary material contains additional details and analyses that complement the main paper.
For clarity, we briefly summarize the contents of each section below.
A link to code and data repository is added in the main paper. 

\begin{list}{--}{\setlength{\leftmargin}{1.8em}
                \setlength{\itemindent}{0em}
                \setlength{\labelsep}{0.6em}
                \setlength{\itemsep}{0.35em}}

\item \textbf{Details on Data Construction} This section provides additional details on the construction of the NIMBUS dataset, including the piecewise radar intensity encoding and dataset specification.
\item \textbf{Data Statistics} This section analyzes the statistical characteristics of radar, satellite, and NWP variables, including precipitation-conditioned distributions and spatial correlation patterns between broader input regions and future target precipitation.
\item \textbf{Implementation Details} This section describes the model implementations, architectural configurations, protocols, and computing environment used in our experiments.
\item \textbf{Additional Results} This section presents additional experimental results, including qualitative comparisons of context size and context aggregation modules, refinement visualizations and input-variable attribution analysis using Integrated Gradients.
\end{list}

\subsection{Details on Data Construction}
This section provides additional details on the construction of the NIMBUS dataset, including radar intensity encoding, modality-specific preprocessing, and the final dataset specification.

\paragraph{Piecewise Radar Intensity Encoding.}
Radar-based precipitation is highly imbalanced, with most pixels near zero and only a small fraction representing moderate or heavy rainfall.
Because direct min-max normalization can suppress these rare high-intensity signals, we encode rainfall into an 8-bit representation using a piecewise transformation inspired by the SEVIR ~\shortcite{veillette2020sevir} decoder.

Let $r$ denote rainfall intensity in mm/hr.
We map $r$ to $u \in \{0,\ldots,254\}$, reserving $u=255$ for masked or invalid pixels.
Weak, moderate, and heavy precipitation are transformed using linear, logarithmic, and power-law mappings, respectively.

The encoding function $E(r)$ is defined as
\begin{equation}
E(r) = \left\{
\begin{array}{ll}
0, & r \le r_0, \\[3pt]
c_1 t(r; r_0, p_{90}), & r_0 < r \le p_{90}, \\[3pt]
\begin{array}{l}
c_1 + (c_2 - c_1) \times \\
\quad \frac{\log(1 + k t(r; p_{90}, p_{99}))}{\log(1+k)},
\end{array} & p_{90} < r \le p_{99}, \\[12pt]
\begin{array}{l}
c_2 + (c_3 - c_2) \times \\
\quad [t(r; p_{99}, p_{99.9})]^{0.7},
\end{array} & p_{99} < r
\end{array}
\right.
\end{equation}

where $t(r;a,b)=(r-a)/(b-a)$ clipped to $[0,1]$. The thresholds $p_{90}$, $p_{99}$, and $p_{99.9}$ are computed from the non-zero rainfall statistics of the training split. We set $r_0=0.1$ mm/hr, $c_1=160$, $c_2=230$, $c_3=254$, and $k=(p_{99}-p_{90})/3$. The final encoded value is obtained by rounding $E(r)$.

This encoding preserves weak rainfall signals while allocating sufficient code space to moderate and heavy precipitation. The value $255$ is reserved exclusively for invalid or masked regions and is excluded from metric computation.

\noindent\textbf{Dataset Specification.}
Table~\ref{tab:nimbus_inputs} summarizes the main dataset specification. 
All input and output fields are resized to $224 \times 224$ after modality-specific preprocessing. 

Sequences are selected based exclusively on rainfall conditions in the input radar frames. Specifically, at least three of the six input frames must satisfy either of the following criteria: (1) at least 10\% of pixels exhibit precipitation exceeding 0.1 mm/h, or (2) the 99th percentile of precipitation intensity is at least 10 mm/h. 
No selection criterion is applied to future target precipitation. 
The dataset contains 9,389 precipitation sequences in total, consisting of 7,284 training/validation samples from May 2021 to December 2024 and 2,105 test samples from 2025. 
Consequently, the dataset includes precipitation decay and dissipation, but excludes initiation from entirely dry initial conditions.

\begin{table}[htbp]
\centering
\caption{NIMBUS spatial input and output specification. All modalities are spatially aligned to the same center location.}
\label{tab:nimbus_inputs}
\resizebox{\linewidth}{!}{%
\setlength{\tabcolsep}{3pt}
\begin{tabular}{l|ccccc}
\toprule
\textbf{Input} & Context setting & Context size & Resolution & \#Channels & \#Time slices \\
\midrule
Radar HSP & Target & 448 km & 0.5 km & 1 & $6$ (10-min) \\
\midrule
 & Target & 448 km & &  \\
Satellite IR105, WV609& $\times 2$ & 896 km & 2 km & 2 & 6 (1-hour) \\
 & $\times 3$ & 1344 km & &  \\
\midrule
 & Target & 448 km & &  \\
NWP variables & $\times 2$ & 896 km & 12 km & 8 & $6$ (1-hour) \\
 & $\times 3$ & 1344 km &  &  \\
\toprule
\textbf{Output} & Context setting & Context size & Resolution & \#Channels & \#Time slices \\
\midrule
Precipitation & Target & 448 km & 0.5 km & 1 & $6$ (1-hour) \\
\bottomrule
\end{tabular}
}
\end{table}

\subsection{Data Statistics}
NIMBUS provides a public and curated benchmark designed for systematic analysis up to a 6-hour horizon. NIMBUS consists of ground-based weather radar, geostationary satellite, and numerical weather prediction (NWP) data. 

\begin{figure*}[t!]
    \centering
    \scalebox{1.00}{
    \includegraphics[width=0.8\textwidth]{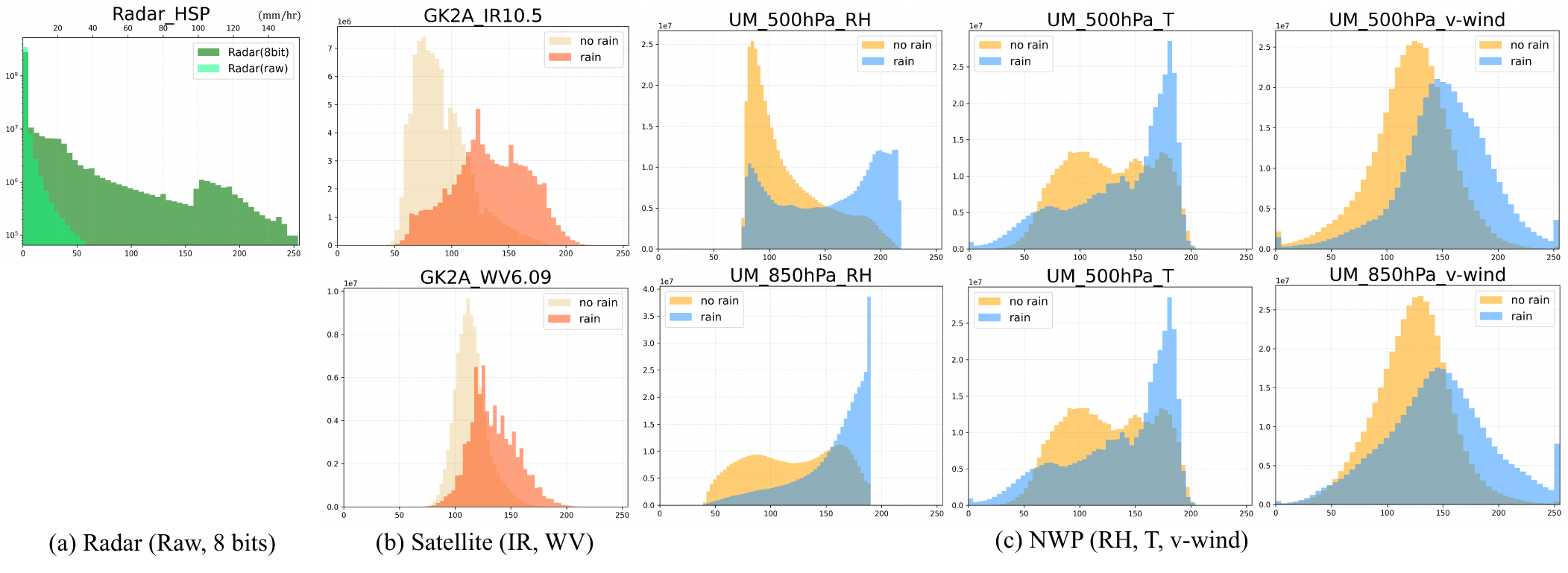}}
    \caption{\textbf{Statistical analysis of input modalities and target precipitation.} (a) Distribution of radar-based precipitation (HSP). The raw rain rate (mm/hr, upper x-axis) exhibits a highly imbalanced distribution dominated by near-zero values, while the scaled 8-bit representation preserves heavy precipitation signals. (b) Satellite observations (IR10.5 and WV6.09 channels) under precipitation and non-precipitation conditions. (c) Distributions of NWP variables (relative humidity, temperature, and v-wind at 500 hPa and 850 hPa)} 
    \label{fig:data_stat} 
\end{figure*}

\paragraph{Target precipitation Distribution.}
We first analyze the distribution of target precipitation in Fig.~\ref{fig:data_stat}(a). The raw radar data exhibit a highly imbalanced distribution dominated by near-zero values.
This imbalance poses a challenge for learning, as models can be biased toward low-intensity samples~\cite{ravuri2021skilful}. To address this, we apply a piecewise normalization that preserves weak precipitation while enhancing moderate and heavy rainfall.

\paragraph{Conditional Distribution of Input Variables.}
Figure~\ref{fig:data_stat}(b) shows distinct conditional distributions under precipitation and non-precipitation conditions.
The IR channel exhibits clear separation, with precipitation associated with higher normalized values and thus lower brightness temperatures, consistent with developed cloud tops.
The WV channel shows a similar but weaker shift.
For NWP variables (Fig.~\ref{fig:data_stat}(c)), relative humidity (RH) and temperature (T) at both pressure levels shift toward higher values under precipitation, while the v-wind also shows a positive mean shift.
These patterns suggest that NWP provides complementary large-scale information on atmospheric moisture, temperature, and meridional transport, although its relationship to surface precipitation is less direct~\cite{gimeno2016major}.

\begin{figure}[H]
    \centering
    \includegraphics[width=0.8\columnwidth]{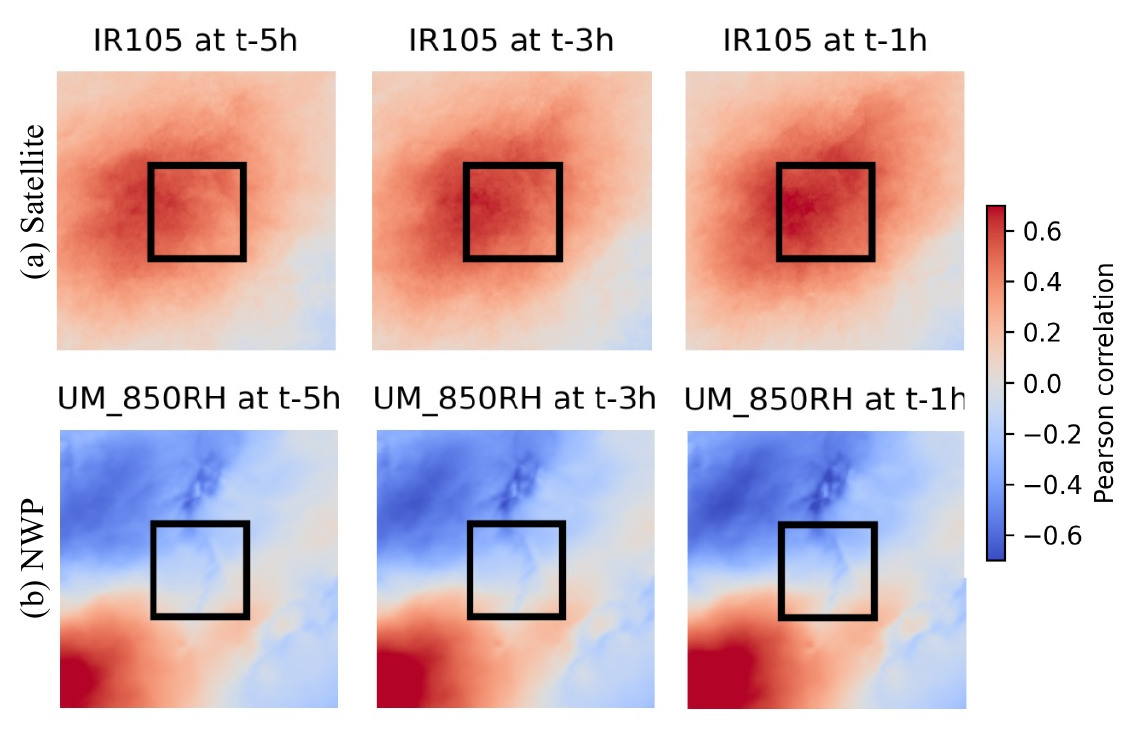}
    \caption{\textbf{Spatial  correlation maps} of satellite IR10.5 and NWP 850 hPa relative humidity (RH) with target precipitation fraction at T+6, computed for input times from T-5, T-3, and T-1. The black rectangle denotes the target area, and the surrounding region represents the larger input context.}
    \label{fig:data_corr} 
\end{figure}

\paragraph{Spatial Correlation Analysis.}
To examine the value of broader spatial context, we compute pixel-wise Pearson correlations between each input variable and the target-area rain fraction six hours later (Fig.~\ref{fig:data_corr}).
The rain fraction is the proportion of target radar pixels exceeding 0.1 mm/hr.
IR105 and UM 850-hPa RH are analyzed over a context three times wider than the target area from $T-5$ to $T$.

For IR105 (Fig.~\ref{fig:data_corr}(a)), correlations are diffuse at earlier times but become localized near the target area toward $T$, consistent with cold cloud tops associated with deep convection.
In contrast, relative humidity (Fig.~\ref{fig:data_corr}(b)) exhibits organized correlations extending beyond the target area, including a moisture-sensitive region to the southwest, suggesting a broader upstream environment associated with future precipitation development~\cite{song2015two}.
These results motivate modality-specific spatial contexts, while seasonal variations indicate that the correlation patterns are not invariant.

\subsection{Implementation Details}
\paragraph{Architectures.}
We use several representative architectures for spatiotemporal precipitation forecasting. All models are adapted to a unified input--output interface for fair comparison. However, since pySTEPS is based on optical flow, it takes an input domain twice as large as the target domain to forecast precipitation over the target region for the 6-hour lead time. For pySTEPS, we use the official implementation\footnote{\url{https://github.com/pySTEPS/pysteps.git}}. For SimVP and ConvLSTM, we build upon publicly available implementations\footnote{\url{https://github.com/argenycw/FACL.git}} and adapt them to our experimental setting. For MetNet-2, as no official implementation is available and the original model assumes different input data, we implement a simplified variant based on the paper. Detailed architectural configurations are summarized in Table~\ref{tab:arch_details}. For Earthformer and CasCast, we follow the implementations provided in the CasCast repository\footnote{\url{https://github.com/OpenEarthLab/CasCast.git}}, and for PreDiff, we follow its official public implementation\footnote{\url{https://github.com/gaozhihan/PreDiff.git}}.

\begin{table*}[htbp]
\centering
\caption{Architecture details.}
\label{tab:arch_details}
%\small
% \setlength{\tabcolsep}{4pt}
\renewcommand{\arraystretch}{1.15}
\resizebox{\textwidth}{!}{
\begin{tabular}{lllll}
\toprule
\textbf{Model} & \textbf{Block} & \textbf{Operation} & \textbf{Resolution} & \textbf{Channels} \\
\midrule

\multirow{3}{*}{3D U-Net}
& Encoder 
& Conv3D $\times 2$ + MaxPool3D, 4 stages
& $224 \times 224 \rightarrow 28 \times 28$
& $C_{\text{in}} \rightarrow 64 \rightarrow 128 \rightarrow 256$ \\
& Decoder
& UpConv3D + skip + Conv3D $\times 2$, 3 stages
& $28 \times 28 \rightarrow 224 \times 224$
& $256 \rightarrow 128 \rightarrow 64$ \\
& Output head
& Conv3D $1 \times 1 \times 1$
& $224 \times 224$
& $64 \rightarrow C_{\text{out}}$ \\

\midrule

\multirow{4}{*}{SimVP}
& Encoder
& Conv2D + GN + LeakyReLU, 4 stages
& $224 \times 224 \rightarrow 56 \times 56$
& $C_{\text{in}} \rightarrow 16$ \\
& Translator
& Inception blocks, 8 stages
& $56 \times 56$
% & $T_{\text{in}}\cdot16 \rightarrow T_{\text{out}}\cdot16$; hidden $=256$ \\
& $T_{\text{in}}\cdot16 \rightarrow 256 \rightarrow T_{\text{out}}\cdot16$ \\ 
& Decoder
& UpConv2D + GN + LeakyReLU, 4 stages
& $56 \times 56 \rightarrow 224 \times 224$
& $16 \rightarrow 16$ \\
& Output head
& Conv2D $1 \times 1$
& $224 \times 224$
& $16 \rightarrow C_{\text{out}}$ \\

\midrule

\multirow{3}{*}{ConvLSTM}
& Encoder
& Conv2D + LeakyReLU + ConvLSTM, 3 stages
& $224 \times 224 \rightarrow 28 \times 28$
& $C_{\text{in}}\rightarrow16\rightarrow64\rightarrow96\rightarrow128$ \\
& Forecaster
& ConvLSTM + UpConv2D + LeakyReLU, 3 stages
& $28 \times 28 \rightarrow 224 \times 224$
& $128\rightarrow96\rightarrow64\rightarrow16$ \\
& Output head
& Conv2D $3 \times 3$ + LeakyReLU + Conv2D $1\times1$
& $224 \times 224$
& $16\rightarrow C_{\text{out}}$ \\

\midrule

\multirow{6}{*}{MetNet-2}
& Spatial encoder
& Conv2D + GN + SiLU, 4 stages
& $224 \times 224 \rightarrow 56 \times 56$
& $C_{\text{in}} \rightarrow 64 \rightarrow 128$ \\
& Temporal agg.
& ConvLSTM $\times 2$
& $56 \times 56$
& $128$ \\
& Context module
& FiLM-DRB $\times 18$
& $56 \times 56$
& $128 \rightarrow 192$ \\
& Decoder
& UpConv2D + FiLM-DRB, 2 stages
& $56 \times 56 \rightarrow 224 \times 224$
& $192 \rightarrow 128 \rightarrow 64$ \\
& Output refine
& FiLM-DRB $\times 4$
& $224 \times 224$
& $64 \rightarrow 64$ \\
& Output head
& Conv2D $3 \times 3$ + GN + SiLU + Conv2D $1 \times 1$
& $224 \times 224$
& $64 \rightarrow C_{\text{out}}$ \\

\bottomrule
\end{tabular}
}
\caption*{\footnotesize 
\textit{Note.} GN denotes Group Normalization. FiLM-DRB denotes a FiLM-conditioned dilated residual block, consisting of GroupNorm, FiLM-based scale and bias modulation from the lead-time embedding, two $3\times3$ convolutions with SiLU activation, and a residual skip connection. In the MetNet-2 context module, FiLM-DRBs use dilation rates repeated over $\{1,2,4,8,16,32\}$.}
\end{table*}

\paragraph{Experimental Protocol.}
Each model is trained once using the fixed seed.
For stochastic inference, CasCast and PreDiff generate 10 and 8 independent predictions, respectively. The ensemble mean is used for deterministic metrics, while CRPS is computed from the ensemble distribution.

\subsection{Additional Results}
\paragraph{Quantitative Result.}
Table~\ref{tab:model_composition} compares the effects of input modalities and context aggregation across different forecasting architectures.
While multimodal inputs improve long-horizon CSI-16 across all three architectures, their benefits vary across evaluation metrics.
Incorporating MaxViT-based context aggregation further improves long-horizon CSI-16 and CRPS for both 3D U-Net and CasCast, although spectral fidelity deteriorates.
Notably, CasCast also benefits from improved high-threshold CSI and reduced false alarms.
These results suggest that the benefits of data and design choices extend beyond deterministic forecasting, but remain dependent on the forecasting objective.

\begin{table*}[t]
\centering
\caption{Effect of input modality composition and context aggregation across forecasting architectures. CSI-16 is reported at T+1, T+3, and T+6, while the remaining metrics are averaged over all six lead times.}
\label{tab:model_composition}

\resizebox{\textwidth}{!}{
\begin{tabular}{lll|ccc|cc|cccc}
\toprule
\multirow{2}{*}{\textbf{Method}} &
\multirow{2}{*}{\textbf{Input}} &
\multirow{2}{*}{\textbf{Configuration}} &
\multicolumn{3}{c|}{\textbf{CSI-16}~$\uparrow$} &
\multicolumn{2}{c|}{\textbf{CSI-th}~$\uparrow$} &
\multirow{2}{*}{\textbf{FAR}~$\downarrow$} &
\multirow{2}{*}{\textbf{FBI}~$\to 1$} &
\multirow{2}{*}{\textbf{CRPS/MAE}~$\downarrow$} &
\multirow{2}{*}{\textbf{RAPSD-LSD(dB)}~$\downarrow$} \\
\cmidrule(lr){4-6} \cmidrule(lr){7-8}
& & & T+1 & T+3 & T+6 & 160 & 219 & & & & \\
\midrule
\multirow{3}{*}{3D U-Net}
& R   & --     & \textbf{0.581} & 0.411 & 0.284 & 0.021 & 0.000 & 0.260 & 0.318 & 0.050 & 15.738 \\
& RSN & Concat     & 0.549 & 0.416 & 0.328 & 0.019 & 0.000 & 0.310 & 0.388 & 0.054 & 15.417 \\
& RSN & Concat+MaxViT & 0.556 & 0.434 & 0.354 & 0.020 & 0.000 & 0.303 & 0.316 & 0.046 & 17.719 \\
\midrule
\multirow{2}{*}{SimVP}
& R   & --     & 0.577 & 0.436 & 0.330 & 0.029 & 0.002 & 0.318 & 0.362 & 0.051 & 17.640 \\
& RSN & Concat     & 0.574 & \textbf{0.444} & \textbf{0.355} & 0.017 & 0.000 & 0.278 & 0.322 & 0.048 & 18.927 \\
\midrule
\multirow{3}{*}{CasCast$^\dagger$}
& R   & --     & 0.566 & 0.398 & 0.280 & 0.153 & 0.034 & 0.711 & 1.223 & 0.040 & 9.711 \\
& RSN & Concat     & 0.531 & 0.402 & 0.321 & 0.171 & 0.030 & 0.732 & 1.667 & 0.044 & 9.176 \\
& RSN & Concat+MaxViT & 0.536 & 0.420 & 0.343 & \textbf{0.186} & \textbf{0.040} & 0.691 & 1.409 & 0.039 & 11.336 \\
\bottomrule
\end{tabular}
}
\textit{Note.} $^\dagger$ CasCast uses 3D U-Net as its
deterministic backbone. CRPS reduces to MAE for
deterministic forecasts.
\end{table*}

\begin{figure}[H]
    \centering
    \includegraphics[width=0.85\columnwidth]{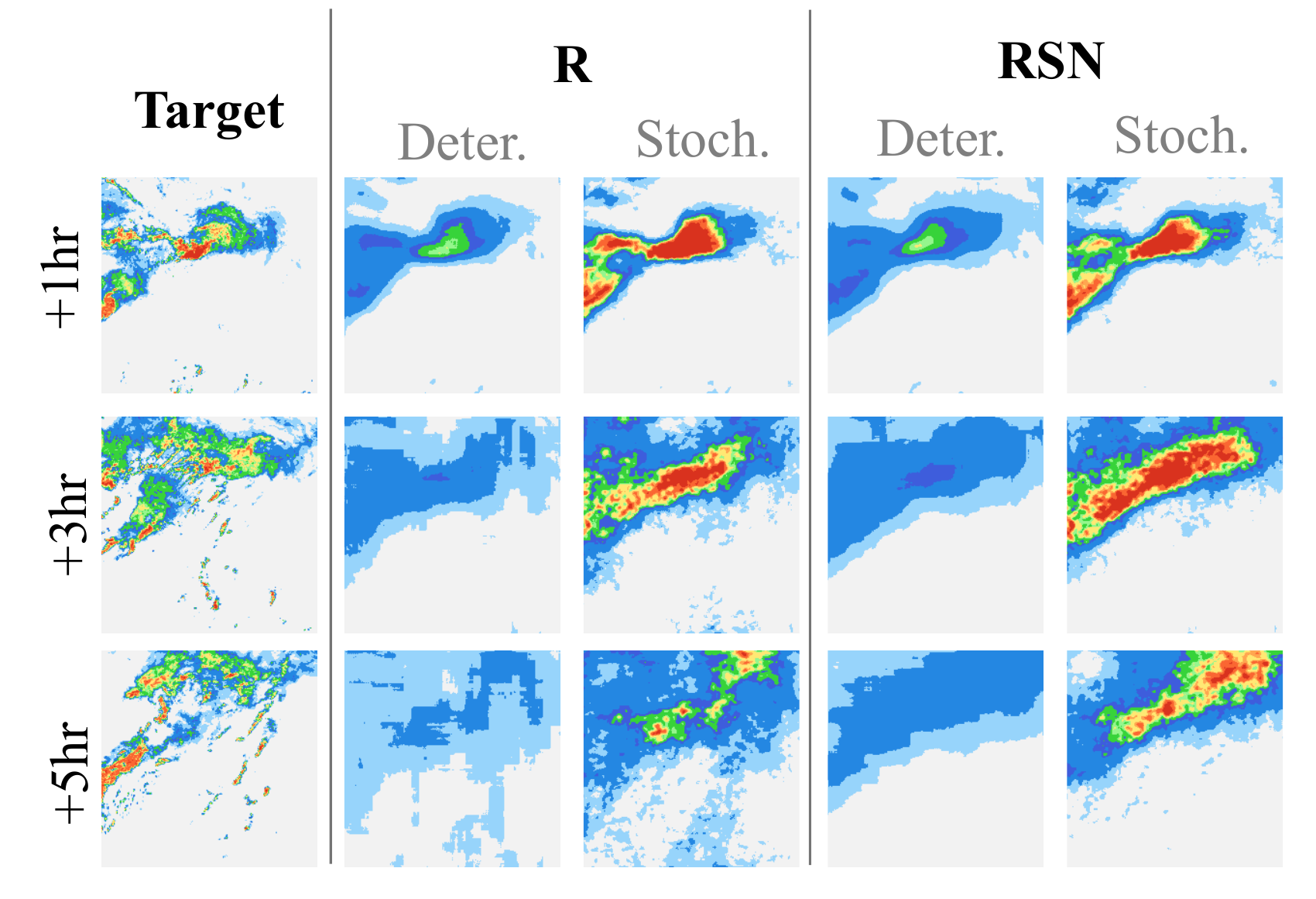}
    \caption{\textbf{Qualitative results across input modalities and architecture.} Deterministic predictions (Deter.) are produced by 3D U-Net, while stochastic predictions (Stoch.) are generated using CasCast. Results are shown for radar-only (R) and multimodal (RSN) inputs.}
    \label{fig:cascast}
\end{figure}

\paragraph{Refinement Results.}
Figure~\ref{fig:cascast} shows diffusion-based refinement conditioned on deterministic forecasts.
We use 3D U-Net as the deterministic backbone and CasCast as the stochastic refinement module. (The original Earthformer backbone of CasCast is replaced for consistency with our baseline setting. The resulting stochastic forecasts show only a marginal CSI-M difference of 0.08.)
Under the same 3D U-Net backbone and RSN input  configuration, diffusion-based refinement increases CSI-160 from 0.019 to 0.171 and reduces RAPSD-LSD  from 15.417 to 9.176 dB, albeit at the cost of a higher FAR.

The stochastic forecasts recover intense precipitation cells more clearly than the deterministic outputs, but often overestimate their extent and location, consistent with the quantitative FAR and FBI results.
Although the R-only and RSN settings produce similar forecasts at 1 hour, the R-only deterministic structure degrades more rapidly at longer lead times.
Accordingly, stochastic refinement cannot fully compensate for an inaccurate deterministic trajectory, highlighting the importance of a reliable conditioning forecast.

\begin{figure}[H]
    \centering
    \includegraphics[width=1.0\columnwidth]{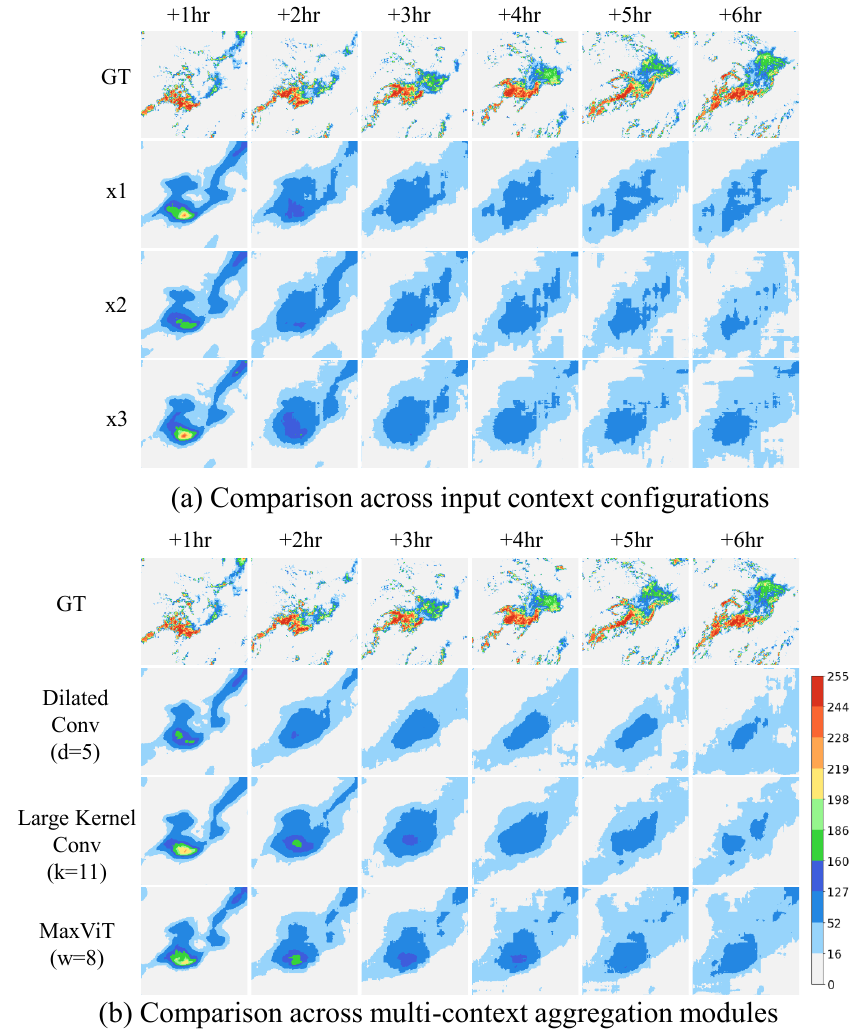}
    \caption{\textbf{Qualitative comparison under the RSN setting.} (a) Predictions from the baseline 3D U-Net without additional modules across different input context sizes (x1, x2, x3). (b) Predictions with different multi-context aggregation modules under the x2 context setting.}
    \label{fig:vis_supple}
\end{figure}

\paragraph{Qualitative Results.}
Figure~\ref{fig:vis_supple} provides additional comparisons of input context and aggregation strategies.
In Fig.~\ref{fig:vis_supple}(a), larger contexts better preserve the shape and extent of precipitation systems at longer lead times, whereas the target-sized setting rapidly loses spatial coherence beyond $T+3$ hours.
Figure~\ref{fig:vis_supple}(b) shows that dilated convolution produces smoother forecasts, while large-kernel convolution and MaxViT better maintain coherent structures, with MaxViT showing the most stable evolution.
These results highlight the importance of both broader context and effective long-range aggregation.

\begin{figure}[hb]
    \centering
    \includegraphics[width=0.8\columnwidth]{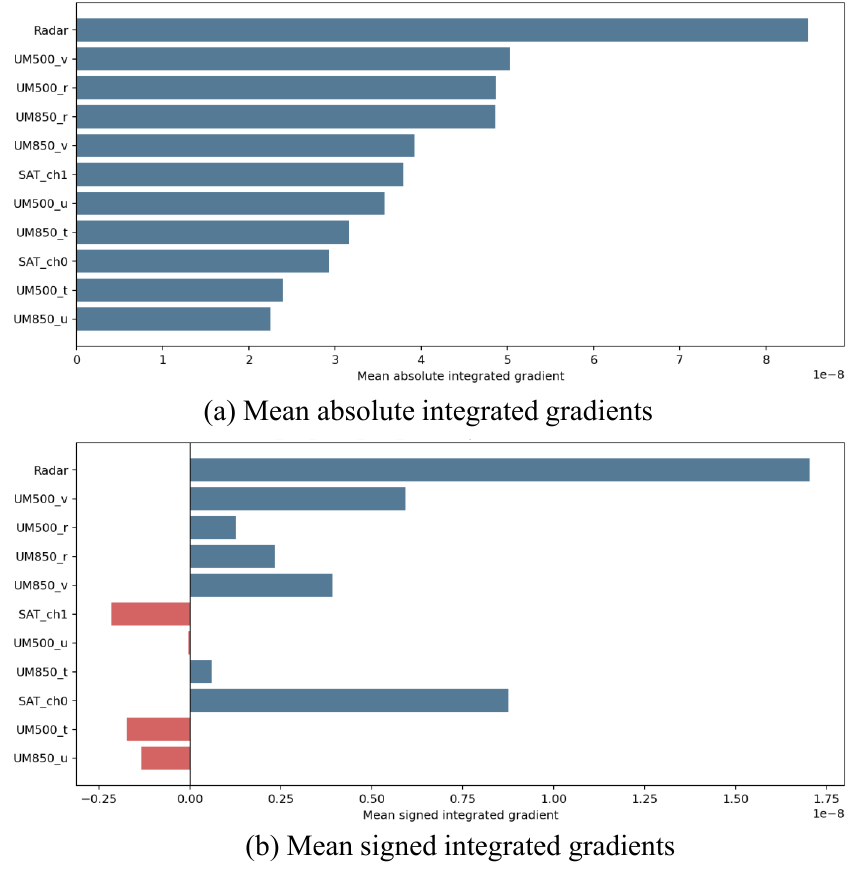}
    \caption{\textbf{Integrated gradients–based attribution analysis across input channels.} (a) Absolute attributions quantify the overall importance of each feature, while (b) signed attributions reveal the direction of influence on precipitation prediction.}
    \label{fig:fig_feature_attr}
\end{figure}

\paragraph{Importance of Input Variables.} 
We analyze channel-wise feature importance using Integrated Gradients, following MetNet-2~\cite{espeholt2022deep}.
Figure~\ref{fig:fig_feature_attr} shows absolute and signed attributions.

Radar has the largest absolute attribution, indicating strong reliance on the current precipitation state.
NWP variables also contribute substantially when considered collectively, whereas satellite channels show smaller contributions.
Signed attributions further reveal distinct roles across variables: radar and several NWP fields contribute positively, while some wind and temperature variables exhibit negative contributions associated with precipitation suppression.
Overall, the model combines strong local radar signals with complementary atmospheric information from NWP.

